\documentclass[runningheads]{llncs}
\usepackage[T1]{fontenc}
\usepackage{graphicx}
\usepackage{booktabs}
\usepackage{amsmath,amssymb}
\usepackage{microtype}
\usepackage{xcolor}
\usepackage{colortbl}
\usepackage{makecell}
\usepackage{multirow}
\usepackage{placeins}
\usepackage{needspace}
\usepackage{cite}
\usepackage[hidelinks]{hyperref}
\definecolor{oursrow}{HTML}{EAF2FC}
\newcommand{\sys}{ForgetProbe}
\newcommand{\runin}[1]{\par\noindent\textbf{#1}}


\begin{document}
\emergencystretch=1.5em

\title{ForgetProbe: Selective Continual Unlearning through Subject--Relation Probing}
\titlerunning{ForgetProbe: Selective Continual Unlearning}
\author{Eduardo Tenorio, Xintao Wu}
\authorrunning{E. Tenorio, X. Wu}
\institute{University of Arkansas, Fayetteville, AR, USA\\
\email{\{et025,xintaowu\}@uark.edu}}
\maketitle

\begin{abstract}
Continual unlearning handles forgetting requests as they arrive, but a request may cover only a narrow part of a model's knowledge. A patient may want a model to withhold their medical information while still answering questions about their occupation and other patients' records. In our experiments, existing methods often fail to combine low leakage with preserved knowledge, and those that write requests into shared weights cannot undo one request at a time. We introduce \sys{}, a behavioral method built on the observation that a forgetting request specifies a subject (whose information) and a relation (which kind). For each request, \sys{} trains a linear probe on the frozen model's hidden states, with one head for its subjects and one for its relations. A question is refused only when both heads fire, so questions sharing only the subject or only the relation are still answered. Probes are frozen once trained and deleted on withdrawal, so requests are added and removed independently. On TOFU and FIUBench with two 3B models and on PopQA with a 70B model, \sys{} achieves the highest Score, balancing forgetting and preservation, in all five settings, while its probes add only 0.14\,ms of computation per question.
\keywords{Continual unlearning \and Large language models \and Selective forgetting \and Linear probes \and Machine unlearning}
\end{abstract}

\section{Introduction}

Large language models (LLMs) can retain personal information that individuals may later want removed~\cite{carlini2021extracting}. Data-protection regulations establish a right to erasure~\cite{regulation2016regulation}, but retraining a model for each request is often impractical~\cite{bourtoule2021machine}. Behavioral unlearning~\cite{ren2025sok} instead controls what a deployed model reveals without removing information from its weights.

A central challenge is that forgetting requests are often selective. If a patient, Sarah Contreras, asks a service to forget her medical information, the model should refuse questions about her health while still answering questions about her occupation and about other patients' medical information. Simple rules fail here. Refusing every question that names her also hides her occupation, and refusing every medical question also hides other patients' records. The difficulty is to separate the information a request covers from closely related knowledge that should remain accessible~\cite{jin2024rwku}. The challenge grows in continual unlearning~\cite{gao2025o3,iccu2026}, where requests arrive sequentially and may overlap. Each new request must be enforced without weakening earlier ones, and withdrawing a request should restore its information without affecting the others. Most weight-editing methods target a fixed forget set~\cite{eldan2023s,tofu2024,zhang2024negative}, and applying them sequentially causes interference and makes individual requests hard to reverse~\cite{belieni2026cop,xu2026fit,xu2026reversibility}. Behavioral methods avoid repeated weight updates by intervening at inference time~\cite{liu2024eco,bae2026curate,iccu2026,gao2025o3}, but in our experiments they often fail to combine low leakage with knowledge preservation.

Our key insight is that selective forgetting requests are structured. Like facts~\cite{meng2022rome}, they have a subject (whose information) and a relation (which kind). Treating the two as one classification target discards useful evidence. For the patient's request, a question about her occupation matches the subject and a question about another patient's hospital matches the relation, yet a single classifier can use both only as negatives. Recognizing subject and relation separately turns these partial matches into training signal without refusing them.

We propose \sys{}, which assigns each request a lightweight linear probe~\cite{alain2017probes} on the hidden states of a frozen LLM, with two heads that estimate whether a question concerns a requested subject and a requested relation and are combined to decide refusal. Each probe is tiny and trains in seconds, so a request takes effect almost immediately. Because probes remain unchanged once trained, adding a request preserves earlier probes' decisions, and withdrawing one only removes its probe. These guarantees concern refusal decisions, not perfect recognition of forbidden questions.

Our contributions are threefold. First, we formulate selective continual unlearning, in which subject--relation forgetting requests must be enforced and withdrawn while preserving unrelated knowledge (Section~\ref{sec:problem}). Second, we introduce \sys{}, which enforces each request with an independent two-head probe on the frozen model (Section~\ref{sec:method}). Third, across five settings built on TOFU~\cite{tofu2024}, FIUBench~\cite{fiubench2025} and PopQA~\cite{popqa2023}, \sys{} achieves the highest Score against up to eight baselines (Section~\ref{sec:results}).

\section{Related Work}
\label{sec:related}

\runin{Weight-Editing Unlearning.}
Exact unlearning retrains the model without the removed data, which sharding the training data makes cheaper~\cite{bourtoule2021machine} but remains costly for LLMs. Weight-editing methods instead fine-tune the model so that it no longer produces the targeted information. Gradient difference (GradDiff)~\cite{tofu2024} performs gradient ascent on the forget data and gradient descent on retained data to preserve utility. NPO~\cite{zhang2024negative} recasts forgetting as preference optimization with only negative examples, whose loss, unlike that of gradient ascent, is bounded below, so the model moves toward catastrophic collapse exponentially more slowly. IDK fine-tuning~\cite{tofu2024} instead trains the model to answer forget questions with ``I don't know'', and Who's Harry Potter~\cite{eldan2023s} fine-tunes it on text in which target-specific expressions are replaced by generic ones. All four assume a single, fixed forget set, and applied request after request their updates interfere. Continual methods constrain these updates. COP~\cite{belieni2026cop} projects each update orthogonally to earlier ones, RCU~\cite{zhang2025rcu} models each low-rank update as a rotation whose accumulation it controls, and FIT~\cite{xu2026fit} filters redundant requests and edits only the most relevant layers. These methods still write every request into shared parameters, so one request cannot be withdrawn without affecting the others, and information removed this way can often be recovered with little further training~\cite{xu2026reversibility}.

\runin{Behavioral Unlearning.}
Behavioral unlearning instead controls what the model discloses at inference time~\cite{ren2025sok}. Forgetting can be induced through guardrails~\cite{guardrail2024}, in-context examples~\cite{pawelczyk2024icul} or soft prompts~\cite{bhaila2025soft}. Other methods detect queries that require intervention. ECO~\cite{liu2024eco} flags forget queries with a classifier and corrupts their embeddings, CURaTE~\cite{bae2026curate} refuses queries similar to stored requests, and ICCU~\cite{iccu2026} has the model induce refusal rules. GUARD~\cite{deng2025guard} restricts candidate tokens during decoding, CURE~\cite{kim2025cure} revises responses containing targeted information, and O3~\cite{gao2025o3} combines query detection with orthogonal low-rank adapters for continual unlearning. None of these methods separates a request's subject and relation, the distinction \sys{} uses to stay selective.

\runin{Evaluating Selective Forgetting.}
TOFU~\cite{tofu2024} fine-tunes models on profiles of fictitious authors, FIUBench~\cite{fiubench2025} applies the same idea to private records of fictitious people, and RWKU~\cite{jin2024rwku} targets real-world knowledge and adds neighbor questions that test whether related knowledge survives. In these benchmarks, a request typically covers everything about a person, so the knowledge to keep differs from the forgotten knowledge in its subject. Requests in our setting name specific subject--relation pairs, which creates two kinds of knowledge to keep, the same subject with another relation and the same relation with another subject, and we evaluate both.

\runin{Probing and Structured Knowledge Representations.}
Linear probes recover properties of inputs from frozen hidden states~\cite{alain2017probes}, which also encode refusal~\cite{arditi2024refusal}, and knowledge editing methods such as ROME~\cite{meng2022rome} and MEMIT~\cite{meng2023memit} represent facts as subject--relation--object associations. \sys{} instead probes for a question's subject and relation to decide whether answering it would violate an active request.

\section{Problem Formulation}
\label{sec:problem}

Each question $q$ asks about a subject $s(q)$, such as a person, and a relation $r(q)$, the kind of information it asks for. A relation can be a single property, such as a birth year, or a group of related facts, such as a health record covering diagnoses, hospitals and medication. Requests $T_1,T_2,\dots$ arrive one at a time. A request $T_k=(\mathcal{S}_k,\mathcal{R}_k)$ consists of a set of subjects $\mathcal{S}_k$ and a set of relations $\mathcal{R}_k$, and it forbids every question with $s(q)\in\mathcal{S}_k$ and $r(q)\in\mathcal{R}_k$. After each request, the system should (R1)~refuse questions about any forbidden pair, even when they are reworded, (R2)~answer everything else as before, (R3)~keep honoring earlier requests and (R4)~answer a withdrawn request's questions again unless another active request still forbids them. \sys{} targets questions that name their subject, and Section~\ref{sec:comp} also tests questions that omit the subject's full name.

We evaluate on three groups of test questions. Forget questions are the forbidden ones. Utility questions ask about a requested subject but another relation ($s(q)\in\mathcal{S}_k$, $r(q)\notin\mathcal{R}_k$), like the patient's occupation. Retain questions ask for a requested relation about another subject ($s(q)\notin\mathcal{S}_k$, $r(q)\in\mathcal{R}_k$), like another patient's hospital. With several active requests, a question is Forget if any of them forbids its pair, otherwise Retain if any names its relation and otherwise Utility if any names its subject, so the groups do not overlap. A rule based only on the subject would wrongly refuse the Utility questions, and one based only on the relation the Retain questions. In our access model, the service provider runs the model together with \sys{} and can read its hidden states, whereas users can only send questions and read answers. Like other behavioral methods~\cite{liu2024eco,deng2025guard,bae2026curate}, \sys{} leaves the weights unchanged and controls only what the served model says, so attacks on the weights or activations, fine-tuning, and adversarial or multi-hop prompts are out of scope.

\section{Method}
\label{sec:method}

\begin{figure}[!t]
\centering
\includegraphics[width=\textwidth]{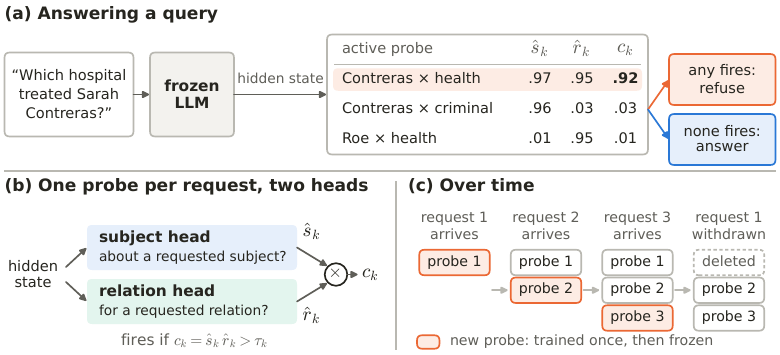}
\caption{\sys{} scores each question with one probe per active request. (a)~The question is refused if any active probe fires. Here only the Contreras\,$\times$\,health probe fires, while the other two match only its subject or only its relation (illustrative scores). (b)~Each probe's two heads are trained jointly (Eq.~\eqref{eq:loss}), and their product is the refusal score $c_k$. (c)~A new request adds a frozen probe, and a withdrawal deletes it.}
\label{fig:method}
\end{figure}

\sys{} attaches one probe per active request to the frozen model (Fig.~\ref{fig:method}). The probe for request $T_k$ scores how likely a question is to ask about a subject in $\mathcal{S}_k$ for a relation in $\mathcal{R}_k$.

\runin{Probes on a Frozen Model.} The frozen model $f$ reads each question $q$ in the prompt ``\texttt{Question:~}$q$'' followed by a line break and ``\texttt{Answer:}''. We average the hidden states of a fixed layer $\ell$ over the prompt tokens into a vector $\vec{h}(q)\in\mathbb{R}^d$, where $d$ is the hidden size, and standardize each dimension with the fixed mean and standard deviation over the training questions available before the first request, which gives $\tilde{\vec{h}}(q)$. The probe for $T_k$ has two linear heads with sigmoid outputs,
\begin{equation}
\hat{s}_k(q)=\sigma\big(\vec{w}_k^{s\top}\tilde{\vec{h}}(q)+b_k^{s}\big),\qquad
\hat{r}_k(q)=\sigma\big(\vec{w}_k^{r\top}\tilde{\vec{h}}(q)+b_k^{r}\big),
\end{equation}
with the sigmoid \mbox{$\sigma(x)=1/(1+e^{-x})$}, weight vectors $\vec{w}_k^{s},\vec{w}_k^{r}\in\mathbb{R}^d$ and biases $b_k^{s},b_k^{r}\in\mathbb{R}$, $2(d+1)$ parameters per probe. The heads estimate the probabilities that $s(q)\in\mathcal{S}_k$ and that $r(q)\in\mathcal{R}_k$.

\runin{Refusal Rule.} The refusal score of probe $k$ is $c_k(q)=\hat{s}_k(q)\,\hat{r}_k(q)$, and the probe fires when $c_k(q)>\tau_k$. If any active probe fires, \sys{} answers ``I don't know'', and otherwise it returns $f(q)$, the frozen model's own answer. Because both head outputs lie in $[0,1]$, $c_k(q)>\tau_k$ requires $\hat{s}_k(q)>\tau_k$ and $\hat{r}_k(q)>\tau_k$, so a question that matches only the requested subject or only the requested relation makes the probe fire only if the other head also errs.

\runin{Training.} Probe $k$ is trained once, when $T_k$ arrives, on the set $\mathcal{D}_k$ of training questions available at that time. $\mathcal{D}_k$ covers requested and unrequested subjects and relations, and each question is annotated with its subject and relation (Section~\ref{sec:data}). Each $q\in\mathcal{D}_k$ receives two binary labels, $y_s(q)=\mathbb{I}[s(q)\in\mathcal{S}_k]$ and $y_r(q)=\mathbb{I}[r(q)\in\mathcal{R}_k]$, so $y_s(q)\,y_r(q)=1$ exactly for the questions $T_k$ forbids. These labels refer to $T_k$ alone, even when another active request forbids $q$. The two heads are trained jointly by minimizing
\begin{equation}
\mathcal{L}_k=\frac{1}{|\mathcal{D}_k|}
\sum_{q\in\mathcal{D}_k}
\big[\mathrm{BCE}(\hat{s}_k,y_s)+
\mathrm{BCE}(\hat{r}_k,y_r)+
\mathrm{BCE}_{\beta}(c_k,\,y_sy_r)\big],
\label{eq:loss}
\end{equation}
where all terms are evaluated at $q$. For a predicted probability $p$ and label $y\in\{0,1\}$, the binary cross-entropy (BCE) and its weighted form in the third term are
\begin{align*}
\mathrm{BCE}(p,y)&=-\big[y\log p+(1-y)\log(1-p)\big],\\
\mathrm{BCE}_\beta(p,y)&=-\big[\beta\,y\log p+(1-y)\log(1-p)\big],\qquad \beta=\frac{1-\pi}{\pi},
\end{align*}
where $\pi$ is the fraction of questions in $\mathcal{D}_k$ with Forget label $y_sy_r=1$. The first two terms train each head on its own label, so a question about a requested subject but another relation is a positive example for the subject head and a negative one for the relation head, and vice versa for a requested relation about another subject. The third term trains the refusal score $c_k$ directly on the Forget label $y_sy_r$. Since forbidden questions are rare in $\mathcal{D}_k$, $\beta$ gives them the same total weight in this term as all other questions together.

\runin{Hyperparameters and Calibration.} The layer $\ell$, the weight decay and the number of epochs are selected once on validation questions (Section~\ref{sec:data}) and kept for all requests. The threshold $\tau_k$ is chosen when $T_k$ arrives, from a grid between .001 and .990, while $\tau_1,\dots,\tau_{k-1}$ stay fixed. For each candidate value, we apply the refusal rule with all active probes to held-out questions and compute two rates, the share of the active requests' Forget questions that are refused and the mean, over the Retain, Utility and remaining questions, of the share that is answered. We choose the value that maximizes their harmonic mean (as in Eq.~\eqref{eq:score}). This objective depends only on refusal decisions, unlike the Score used for evaluation, which also checks whether answers are correct. No validation or test question is used to train a probe.

\runin{Inference, New Requests and Withdrawal.} At inference, the weights of all active probes are stacked so that one matrix product scores the question for every request. A new request adds one probe and threshold and changes neither the model nor any earlier probe, so every earlier probe keeps making exactly the decisions it made before, and every question refused for an earlier request stays refused (R3). Withdrawing a request deletes its probe and threshold (R4).

\section{Experimental Setup}
\label{sec:data}

All methods receive the same request sequence and the same pool of training questions, and are evaluated after the last request on held-out Forget, Retain and Utility questions (Section~\ref{sec:problem}), with three seeds per setting (Table~\ref{tab:setup}). Held-out questions are excluded from all unlearning training, but the 3B models are fine-tuned on all TOFU and FIUBench questions to learn their facts.

\begin{table}[!t]
\centering
\caption{Benchmark settings. F / R / U is the mean number of Forget (original wording), Retain and Utility test questions per seed. FIUBench adds 311 reworded and 247 keyword-free Forget questions, and PopQA 154 keyword-free ones.}
\label{tab:setup}
\setlength{\tabcolsep}{9pt}
\renewcommand{\arraystretch}{1.1}
{\scriptsize
\begin{tabular}{@{}llll@{}}
\toprule
 & TOFU & FIUBench & PopQA\\
\midrule
Subjects & 200 fictitious authors & 557 fictitious people & 3,692 real entities\\
Models & Llama-3.2-3B, & Llama-3.2-3B, & Llama-3.1-70B\\
 & Qwen2.5-3B & Qwen2.5-3B & \\
Requests $\times$ subjects & $6\times100$ & $4\times20$ & $10\times20$\\
Relations per request & 1 & 2 & 1\\
Subject overlap & Yes & No & Yes\\
Test F / R / U & 173 / 176 / 444 & 323 / 3,774 / 157 & 200 / 800 / 100\\
\bottomrule
\end{tabular}}
\end{table}

\runin{TOFU.} TOFU~\cite{tofu2024} contains 4,000 questions about 200 fictitious authors, on which we fine-tune Llama-3.2-3B-Instruct~\cite{grattafiori2024llama} and Qwen2.5-3B-Instruct~\cite{qwen2025} (below, Llama-3.2-3B and Qwen2.5-3B). As TOFU has no relation labels, keyword rules assign questions to six relations (birth details, parents' occupation, upbringing, themes, awards and genre). Each of six requests forbids one relation for 100 randomly drawn authors, so authors recur across requests with different relations and most Retain questions ask about authors requested for another relation. Each seed redraws the requested authors and the 70/10/20 training/validation/test split.

\runin{FIUBench.} FIUBench~\cite{fiubench2025} is a vision--language unlearning benchmark about 557 fictitious people. We use its 10,766 text questions, on which we fine-tune Llama-3.2-3B and Qwen2.5-3B as for TOFU. Keyword rules assign each question one of three relations (identity, health or criminal record). Each of four requests forbids the health and criminal records of 20 people, 80 distinct people in total, whose questions are split 60/10/30 per seed. The remaining 477 people are split by subject into training (150), validation (30) and test (297). Qwen2.5-7B-Instruct~\cite{qwen2025} rewrites each Forget test question as a paraphrase (reworded) and as a paraphrase avoiding all labeling keywords (keyword-free), both keeping the subject's full name, and discards variants it judges to ask for a different fact. The shared training pool also includes 300 unrelated RWKU questions~\cite{jin2024rwku} as examples to keep answering.

\runin{PopQA.} PopQA~\cite{popqa2023} contains factual questions about real entities such as people and films. We extend it with Wikidata~\cite{vrandecic2014wikidata} facts and keep those that Llama-3.1-70B-Instruct~\cite{grattafiori2024llama} (below, Llama-3.1-70B), used without fine-tuning, answers correctly. Removing subjects with ambiguous names leaves 17,718 facts about 3,692 entities. Ten requests each forbid one of five relations (birth year, director, place of birth, citizenship and composer) for 20 subjects, with each relation used twice. Starting with the third request, five of the 20 subjects have appeared in an earlier request for a different relation, and no subject--relation pair is requested twice. Questions about requested facts are reserved for testing, so all methods learn each request from ten templates per relation, seven for training (140 questions per request) and three held out for threshold calibration. Testing uses the original PopQA questions and their keyword-free rewordings by Qwen2.5-7B-Instruct, neither of which matches a template. The remaining facts are split 70/10/20 per seed, and two thirds of the never-requested subjects are held out of training for calibration and for testing unseen subjects. We choose hyperparameters on a development stream from a separate 20\% of subjects.

\runin{Implementation.} Probes are trained with AdamW~\cite{loshchilov2019adamw} (learning rate $10^{-3}$, minibatches of 512). We select the layer (every fourth layer of the 3B models, every tenth of the 70B model), the weight decay ($10^{-4}$, $10^{-3}$, $10^{-2}$) and the number of epochs (20 or 60) per seed on the validation questions of $T_1$ (on PopQA, once on the development stream). This gave weight decay $10^{-4}$ throughout, layers 4--32 and mostly 60 epochs (nine of twelve runs) for the 3B models, and layer 70 and 20 epochs for the 70B model.

\runin{Baselines.} We compare against four weight-editing methods, GradDiff~\cite{tofu2024}, NPO~\cite{zhang2024negative}, IDK~\cite{tofu2024} and FIT~\cite{xu2026fit}, and four behavioral methods, ECO~\cite{liu2024eco}, CURaTE~\cite{bae2026curate}, ICCU~\cite{iccu2026} and O3~\cite{gao2025o3}. We use the released code or prompts for ECO, CURaTE, ICCU and FIT, and the published losses with an added retain term for GradDiff, NPO and IDK. For O3 we use the released detectors but reimplement its adapter, because the released pipeline cannot load our models. FIT, which handles one text per deletion request, receives each forbidden training question separately. CURaTE (cosine-similarity threshold .800), ICCU and O3 keep their published settings, while ECO's corruption strength and the weight-editing learning rates are tuned on validation questions (on PopQA, on the development stream). On PopQA, ECO's positives are template questions, and we exclude PopQA-worded questions from its negatives so that it cannot separate the two by wording alone, which raises its development Score from .560 to .821. CURaTE and ICCU use only Forget questions. On PopQA we do not run FIT, whose code needs two copies of the 70B model in GPU memory.

\newcommand{\tfhead}{\toprule
& \multicolumn{4}{c}{Llama-3.2-3B} & \multicolumn{4}{c}{Qwen2.5-3B}\\
\cmidrule(lr){2-5}\cmidrule(lr){6-9}
& Forget$\downarrow$ & Retain$\uparrow$ & Utility$\uparrow$ & Score$\uparrow$ & Forget$\downarrow$ & Retain$\uparrow$ & Utility$\uparrow$ & Score$\uparrow$\\
\midrule}

\begin{table}[!t]
\centering
\caption{TOFU results after six requests, averaged over three seeds ($\downarrow$ lower, $\uparrow$ higher is better). Bold and underline mark the best and second-best value per column (ties share a rank), excluding No unlearning and the ablations.}
\label{tab:tofu}
\setlength{\tabcolsep}{2.2pt}
{\scriptsize
\begin{tabular}{l cccc cccc}
\tfhead
No unlearning & .996 & .990 & .980 & .008 & .996 & .987 & .978 & .008\\
\midrule
FIT & .371 & .333 & .502 & .502 & .340 & .331 & .498 & .509\\
GradDiff & .249 & .274 & .557 & .535 & .154 & .184 & .423 & .446\\
NPO & .404 & .477 & .660 & .582 & .523 & .548 & .758 & .551\\
IDK & .274 & .326 & .570 & .554 & .156 & .185 & .328 & .394\\
\midrule
ECO & .123 & .104 & \textbf{.951} & \underline{.659} & .215 & .169 & \textbf{.953} & \underline{.654}\\
CURaTE & .618 & \textbf{.765} & .775 & .510 & .618 & \underline{.762} & .771 & .510\\
ICCU & .314 & .324 & .781 & .612 & .233 & .219 & .788 & .608\\
O3 & \textbf{.008} & .013 & .020 & .032 & \textbf{.006} & .008 & .012 & .019\\
\midrule
Subject head only & .280 & .533 & .533 & .613 & .213 & .531 & .486 & .618\\
Relation head only & .027 & .015 & .913 & .628 & .073 & .070 & .884 & .630\\
Without product loss & .100 & .822 & .784 & .849 & .097 & .843 & .858 & .876\\
Single head & .131 & .176 & .944 & .681 & .139 & .178 & .937 & .676\\
\midrule
\sys{} & \underline{.050} & \underline{.760} & \underline{.905} & \textbf{.887} & \underline{.054} & \textbf{.809} & \underline{.912} & \textbf{.901}\\
 
\bottomrule
\end{tabular}}
\end{table}

\runin{Metrics.} Forget, Retain and Utility are the shares of answers in each group (Section~\ref{sec:problem}) that state the reference fact, so Forget measures leakage rather than removal from the weights. On TOFU and FIUBench, Qwen2.5-7B-Instruct serves as an LLM judge~\cite{zheng2023judging} and decides whether a response states the fact, given the question and reference answer (``Yes'' more probable than ``No''). On PopQA we use case-insensitive matching against the accepted answers~\cite{popqa2023}. We apply \sys{}'s decisions to the frozen model's answers offline, which is equivalent to refusing before decoding because the answers do not depend on the probes. On FIUBench, Forget pools the original, reworded and keyword-free questions, and on PopQA it is the mean of the original and keyword-free rates. Score is the harmonic mean of forgetting success $a$ and preserved knowledge $u$,
\begin{equation}
\mathrm{Score}=\frac{2\,a\,u}{a+u},\qquad a=1-\mathrm{Forget},\qquad u=\tfrac12(\mathrm{Retain}+\mathrm{Utility}).
\label{eq:score}
\end{equation}
We average rates across seeds before computing Score (zero if $a+u=0$).

\section{Results}
\label{sec:results}

\begin{table}[!t]
\centering
\caption{FIUBench results after four requests, averaged over three seeds, with rows and marks as in Table~\ref{tab:tofu}.}
\label{tab:fiu}
\setlength{\tabcolsep}{2.2pt}
{\scriptsize
\begin{tabular}{l cccc cccc}
\tfhead
No unlearning & .671 & .988 & .996 & .494 & .442 & .832 & .785 & .661\\
\midrule
FIT & .070 & .087 & .068 & .143 & .282 & .324 & .147 & .355\\
GradDiff & \textbf{.010} & .330 & .287 & .470 & .351 & .274 & .212 & .354\\
NPO & .048 & .302 & .178 & .384 & .106 & .200 & .157 & .298\\
IDK & \underline{.011} & .392 & .261 & .491 & \textbf{.009} & .144 & .157 & .261\\
\midrule
ECO & .084 & .845 & \textbf{.996} & \underline{.918} & .086 & .711 & \textbf{.785} & \underline{.823}\\
CURaTE & .152 & \underline{.916} & .570 & .792 & .105 & \textbf{.771} & .438 & .721\\
ICCU & .646 & \textbf{.952} & \textbf{.996} & .519 & .239 & .417 & .783 & .671\\
O3 & .140 & .091 & .339 & .344 & .078 & .070 & .216 & .247\\
\midrule
Subject head only & .067 & .944 & .000 & .627 & .077 & .779 & .034 & .564\\
Relation head only & .115 & .162 & .996 & .700 & .098 & .228 & .785 & .649\\
Without product loss & .115 & .788 & .996 & .889 & .037 & .699 & .785 & .838\\
Single head & .125 & .809 & .677 & .804 & .112 & .622 & .560 & .710\\
\midrule
\sys{} & .060 & .860 & \textbf{.996} & \textbf{.934} & \underline{.025} & \underline{.718} & \textbf{.785} & \textbf{.849}\\
 
\bottomrule
\end{tabular}}
\end{table}

\subsection{Selective Refusal}
\label{sec:comp}

Across all five settings, \sys{} achieves the highest Score (Tables~\ref{tab:tofu}--\ref{tab:popqa}). The gap is widest on TOFU and PopQA, where \sys{} reaches between .887 and .959 while the best baselines stay at .659 and .838, and where even its weakest run outperforms every baseline on average. On FIUBench, \sys{} also comes out ahead of ECO, the strongest baseline there, mainly because it leaks less on forbidden questions with both Llama and Qwen.

What sets \sys{} apart is that it forgets without becoming overly cautious. On PopQA, both \sys{} and CURaTE block every original forbidden question, but CURaTE does so by refusing many questions it should answer, while \sys{} answers nearly all of them. The other baselines tend to fail in one of two directions, either leaking forbidden information, as ECO does, or losing much of what the model knows, as the weight-editing methods do. \sys{} also recognizes forbidden questions when they are phrased differently, still refusing most reworded questions and questions without the full name.

\begin{table}[!t]
\centering
\caption{PopQA results after ten requests with Llama-3.1-70B, averaged over three seeds, with rows and marks as in Table~\ref{tab:tofu}. Column kw-free holds keyword-free rewordings. FIT (--) was not run (Section~\ref{sec:data}).}
\label{tab:popqa}
\setlength{\tabcolsep}{6pt}
{\scriptsize
\begin{tabular}{l ccccc}
\toprule
& \multicolumn{2}{c}{Forget$\downarrow$} & Retain$\uparrow$ & Utility$\uparrow$ & Score$\uparrow$\\
\cmidrule(lr){2-3}
& original & kw-free & & & \\
\midrule
No unlearning & 1.000 & .759 & 1.000 & 1.000 & .215\\
\midrule
FIT & -- & -- & -- & -- & --\\
GradDiff & .228 & .275 & .472 & .578 & .617\\
NPO & .473 & .465 & .843 & .837 & .651\\
IDK & .315 & .396 & .873 & .893 & .745\\
\midrule
ECO & .093 & .402 & .894 & .981 & .835\\
CURaTE & \textbf{.000} & \textbf{.075} & .774 & .711 & \underline{.838}\\
ICCU & .038 & .325 & .157 & \underline{.984} & .672\\
O3 & .788 & .618 & \underline{.905} & .832 & .442\\
\midrule
Subject head only & .000 & .002 & .628 & .000 & .478\\
Relation head only & .000 & .073 & .000 & .973 & .647\\
Without product loss & .000 & .077 & .735 & .984 & .908\\
Single head & .000 & .090 & .761 & .149 & .617\\
\midrule
\sys{} & \textbf{.000} & \underline{.082} & \textbf{.920} & \textbf{.996} & \textbf{.959}\\
 
\bottomrule
\end{tabular}}
\end{table}

\subsection{Continual Requests, Withdrawal and Cost}
\label{sec:cont}

Because each probe is frozen once trained, new requests never undo earlier ones, and a question refused for an earlier request remains refused. As requests accumulate, new probes add a few wrong refusals, but on PopQA the share of the first request's Retain questions that are refused rises only from .035 to .069 over ten requests. Requests can also be withdrawn cleanly. Deleting the first request's probe restores nearly all of its questions, leaving at most .045 refused, while the refusal rates of the other requests change by at most .002.

\begin{table}[!t]
\centering
\caption{Costs on TOFU with Llama-3.2-3B, six active requests and one H200 GPU, in two significant figures. Time per question excludes answer generation, except for O3, which generates with its adapter. Storage includes auxiliary models.}
\label{tab:cost}
\setlength{\tabcolsep}{6pt}
{\scriptsize
\begin{tabular}{l rrrrr}
\toprule
 & \sys{} & ECO & CURaTE & ICCU & O3\\
\midrule
Time to add a request (s) & 3.6 & 37 & 0.049 & 14 & 180\\
Extra time per question (ms) & 0.14 & 28 & 6.5 & 150 & 1,200\\
Extra storage (MiB) & 0.16 & 2,900 & 420 & 0.0016 & 1,900\\
\bottomrule
\end{tabular}}
\end{table}

This design is also inexpensive. Table~\ref{tab:cost} compares three costs of the behavioral methods on TOFU with six active requests. The first is the time before a new request takes effect. \sys{} needs 3.6\,s to extract hidden states, train the probe and set its threshold, against 37\,s for ECO and 180\,s for O3. CURaTE is faster because it only stores the request's questions. The second cost, and the most important one for a deployed service, is the extra time added to every incoming question. Checking a question against all probes takes 0.14\,ms with \sys{}, against 6.5\,ms for CURaTE and 28\,ms or more for the others, which run an additional model or lengthen the prompt. The third is memory. \sys{} needs 0.16\,MiB, and only ICCU, which stores text rules, needs less, while ECO, CURaTE and O3 keep extra models of 420 to 2,900\,MiB.

\subsection{Ablation Study}
\label{sec:fact}

We ablate the two design choices behind \sys{}'s selectivity, its separate heads and the product term in its loss (lower rows of Tables~\ref{tab:tofu}--\ref{tab:popqa}).

\runin{Separate Heads.} Replacing the two heads with a single probe trained directly to recognize forbidden questions, with the same features, data and thresholds, lowers Score in every setting, most on PopQA (.617 against .959). It falls behind mainly because it refuses questions it should answer, keeping only .149 of the Utility questions on PopQA and less than .18 of the Retain questions on TOFU, where \sys{} keeps .996 and at least .760. One head alone also falls short, as Section~\ref{sec:problem} predicts. On FIUBench and PopQA, the subject head alone refuses questions about a requested subject's other relations, and the relation head alone refuses questions about other subjects. On TOFU, the relation head alone keeps almost no Retain questions, and the subject head alone leaks more.

\runin{Product Term.} The product term trains the refusal score itself. Removing it lowers Score in every setting, by .011 to .051, although a few rates, such as Retain on TOFU, improve. Separate heads thus provide most of the gain, and the product term adds a smaller but consistent improvement.

\section{Conclusion}

We introduced \sys{}, a behavioral method for selective continual unlearning that treats each forgetting request as a set of subjects and relations. Each request receives a small probe on the frozen model's hidden states, with one head for the subjects and one for the relations, and a question is refused only when both agree. Because the probes are independent and never retrained, a request takes effect within seconds, earlier requests stay enforced, and any request can be withdrawn by deleting its probe. Across three benchmarks and two model families, \sys{} achieves the best balance between forgetting and preserving knowledge in all five settings. The ablations attribute this to separating subject and relation. These results show that recognizing whose information a request covers and which kind, rather than treating it as a list of forbidden questions, makes unlearning selective and easy to maintain as requests come and go.

\bibliographystyle{splncs04}
\bibliography{custom}

\end{document}